%% file: main.tex
\pdfoutput=1

\documentclass[10pt,twocolumn,letterpaper]{article}

\usepackage[pagenumbers]{cvpr} %

\input{preamble}

\definecolor{cvprblue}{rgb}{0.21,0.49,0.74}
\usepackage[pagebackref,breaklinks,colorlinks,allcolors=cvprblue]{hyperref}

\def\confName{CVPR}
\def\confYear{2027}

\title{Boosting Continual Blind Image Quality Assessment with Distribution-Guided Mixture-of-Experts Adapters}

\author{
Kangning Ye$^{1}$\quad
Yunhao Li$^{1}$\quad
Sijing Wu$^{1}$\quad
Weixia Zhang$^{1}$\\
Fan Li$^{2,3}$\quad
Yucheng Zhu$^{1}$\quad
Guangtao Zhai$^{1}$\\[0.5em]
$^{1}$Shanghai Jiao Tong University\qquad
$^{2}$Xi'an Jiaotong University\qquad
$^{3}$Xinjiang University
}

\begin{document}
\maketitle
\suppressfloats[t] %
\input{sec/0_abstract}
\input{sec/1_intro}

\input{sec/2_related}

\input{sec/3_method}
\input{sec/4_experiments}

\input{sec/5_conclusion}

{
    \small
    \bibliographystyle{ieeenat_fullname}
    \bibliography{main}
}

\end{document}

%% file: preamble.tex
\usepackage{multirow}
\usepackage{makecell}
\usepackage{array}
\usepackage{bm}
\usepackage{pifont}
\usepackage{tabularx}
\usepackage{arydshln} %

\newcommand{\ours}{\textsc{MAC-IQA}\xspace}

\usepackage{placeins}
\usepackage{adjustbox}
\usepackage{algorithm}
\usepackage{algpseudocode}

\usepackage{float}
\usepackage{needspace}

\usepackage{stfloats}

%% file: sec/0_abstract.tex
\begin{abstract}

Continual blind image quality assessment (IQA) has attracted increasing attention, aiming to enable models to progressively learn from diverse IQA datasets. However, preventing catastrophic forgetting of previously learned quality knowledge when new datasets arrive remains a major challenge. To address this issue, we propose MAC-IQA, a vision-language framework with distribution-guided mixture-of-experts adapters for continual blind IQA. Built upon pretrained CLIP, MAC-IQA incorporates lightweight wavelet-aware vision expert adapters and text expert adapters into both encoders to learn dataset-specific quality representations. During training, the expert pool is progressively expanded to cover new datasets while retaining previously learned knowledge. For inference, we introduce multi-layer Mahalanobis identification (MMI) to estimate dataset identity probabilities based on dataset-specific feature distributions. Based on these probabilities, probabilistic mixed routing (PMR) efficiently composes experts to predict image quality without repeatedly encoding test images. Finally, an expert pruning strategy is employed to balance prediction performance and model capacity. Extensive experiments demonstrate that MAC-IQA consistently outperforms existing continual blind IQA methods.

\end{abstract}

%% file: sec/1_intro.tex
\section{Introduction}
\label{sec:intro}
\begin{figure}[t]
\centering
\includegraphics[width=\columnwidth]{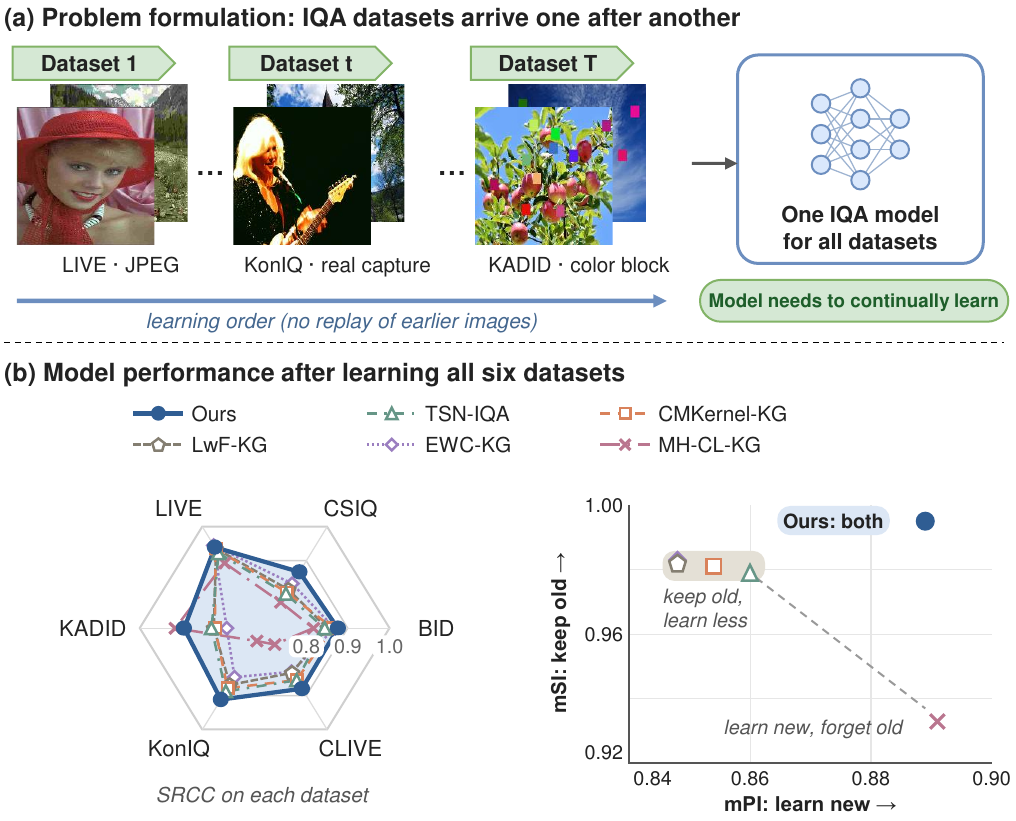}
\caption{Continual blind IQA. (a) Datasets arrive one after another and must be learned without replaying earlier images. (b) Results after six datasets: SRCC on each dataset (left) and plasticity versus stability (right).}
\label{fig:radar}
\end{figure}

No-Reference Image Quality Assessment (NR-IQA), aka blind image quality assessment (BIQA), aims at automatically predicting the perceptual quality of images without access to reference images. It plays a significant role in various image processing applications, including image capture, compression, transmission, enhancement and so on. With the rapid development of capturing devices, computational photography, and generative models, images have become increasingly diverse in terms of visual content, distortion characteristics, and application scenarios. Consequently, IQA datasets have continued to evolve, covering a wider range of image types and quality assessment criteria. Considering these facts, training a blind image quality assessment model which can continuously adapt to new IQA datasets without forgetting previously learned knowledge remains a significant problem. Conventional IQA models are typically trained on a fixed dataset and require retraining or fine-tuning when new datasets become available. This learning paradigm is inefficient for learning in a continuously evolving environment, particularly when previous IQA datasets are inaccessible or computational resources are limited. Therefore, continual image quality assessment has emerged as a promising direction to progressively learn quality knowledge from a sequence of IQA datasets while preserving learned knowledge.

However, applying continual learning for blind image quality assessment remains challenging, primarily due to the problem of catastrophic forgetting. When a model learns a new IQA dataset, the newly acquired knowledge may interfere with previous knowledge, leading to degraded performance on earlier IQA datasets. Existing methods mainly address this issue through memory replay or feature regularization. Memory replay-based methods use stored data or features to prevent knowledge forgetting, which introduces additional computational costs. Feature regularization methods use knowledge distillation or dataset-specific normalization to regulate the learned features. Despite these efforts, most methods still rely on a shared backbone across datasets, making it difficult to prevent knowledge interference during continual fine-tuning.

Considering these facts, how to effectively separate the quality knowledge of different IQA datasets within a model remains an important problem. Inspired by the mixture-of-experts (MoE) framework, which employs different experts to handle specific tasks, we explore its potential for continual blind IQA by introducing multiple experts to learn dataset-specific quality knowledge with limited computational overhead. However, applying MoE to continual blind IQA still faces two major challenges. First, an effective expert design is needed to capture diverse quality information while keeping each expert lightweight and efficient. Second, the dataset identity of a test image is unknown during inference, requiring the model to automatically select and combine appropriate experts. Since different IQA datasets may contain images with similar contents and distortion characteristics, simply selecting a single expert may not be sufficient. Therefore, how to effectively determine the combination of experts is crucial for making full use of the knowledge learned from different datasets.

To address these problems, we propose MAC-IQA, a vision-language framework with distribution-guided mixture-of-experts adapters for continual blind IQA (\cref{fig:framework}). Built upon a frozen CLIP model, MAC-IQA scores an image by matching its feature with learnable text prompts of five quality levels, and incorporates lightweight quality expert adapters into every layer of both the vision and text encoders. To avoid forgetting, MAC-IQA progressively expands its expert pool to learn each new dataset while keeping the experts, routers, and prompts of earlier datasets fixed, and an expert pruning strategy is applied to remove unnecessary new experts to balance quality prediction performance and expert capacity. To effectively capture quality information, MAC-IQA adopts wavelet-aware vision expert adapters with a Haar wavelet branch to model local frequency information, and text expert adapters to extract language features for each dataset. All vision and text experts are lightweight adapters mounted on each layer of the vision and text encoders. To precisely predict quality scores of an image with unknown dataset identity, MAC-IQA adopts multi-layer Mahalanobis identification (MMI) to estimate the probability that an image belongs to each learned dataset from dataset-specific feature distributions across the layers of the frozen image encoder, and probabilistic mixed routing (PMR) to efficiently combine the routers of all datasets according to these probabilities within every layer and output the quality scores.

Our main contributions are summarized as follows:
\begin{itemize}
\item We propose MAC-IQA, a vision-language model-based framework with distribution-guided mixture-of-experts adapters for continual blind IQA, including a wavelet-aware vision expert adapter, a text expert adapter and an efficient expert pruning strategy.
\item We propose multi-layer Mahalanobis identification (MMI) to estimate the dataset probabilities of a test image from multi-layer feature distributions through Mahalanobis distance, and probabilistic mixed routing (PMR) to efficiently compose the experts with these probabilities in a single adapted forward pass.
\item Extensive experiments on the standard datasets show that MAC-IQA consistently outperforms existing continual blind IQA methods, demonstrating the effectiveness of our method.
\end{itemize}

%% file: sec/2_related.tex
\section{Related Work}
\label{sec:related}

\paragraph{Image Quality Assessment.}
Image quality assessment (IQA) plays an important role in various applications, including video aesthetics~\cite{li2026videoaesbench}, AI-generated videos~\cite{wu2026multi}, and 3D content~\cite{wu2026fmreward}. Existing IQA datasets cover synthetic distortions, authentic photographic distortions, and AI-generated content~\cite{zhang2023biqacl,li2023agiqa3k}. LIVE and KADID-10k provide controlled synthetic distortions, whereas LIVE Challenge (CLIVE) and KonIQ-10k contain photographs with authentic distortions. Such diversity challenges IQA models to adapt to varying content and distortion characteristics. Blind IQA methods have evolved from handcrafted natural scene statistics~\cite{mittal2012brisque,mittal2013niqe} to learned representations~\cite{zhang2020dbcnn,su2020hyperiqa}. More recently, vision--language models have introduced semantic priors into IQA~\cite{wang2023clipiqa, qclip, zhang2023liqe}. CLIP-IQA~\cite{wang2023clipiqa} compares antonym prompt pairs, while LIQE~\cite{zhang2023liqe} learns quality-related image--text correspondences across datasets. Besides, DeQA-Score~\cite{you2025deqa} trains large multimodal models with score distributions, and Lmm-vqa~\cite{ge2025lmm} utilizes multi-task learning. Large multimodal models have also been applied to quality assessment of face videos~\cite{wu2025fvq} and dynamic digital humans~\cite{li2026dhqa}. To enable continual adaptation across heterogeneous datasets, we extend LIQE with learnable prompt contexts following CoOp~\cite{zhou2022coop}, reusable expert adapters, and dataset-specific routing based on noisy top-$k$ gating~\cite{shazeer2017moe}.

\paragraph{Continual Blind IQA.}
Continual blind IQA requires learning new datasets while retaining earlier quality predictors. Moreover, the dataset identity of a test image is not available at test time. LwF-KG~\cite{zhang2023biqacl} combines distillation, dataset-specific heads, and K-means gating to construct a continual quality assessment model. TSN-IQA~\cite{zhang2024tsn} isolates task-specific normalization parameters, and CMKernel~\cite{li2024cmkernel} transfers channel-attention information. Other approaches, including LIQA~\cite{liu2023liqa} and SILF~\cite{ma2023silf}, rely on replay or parameter isolation. However, mixture-of-experts (MoE) models have not been adopted for continual image quality assessment. MoE-Adapters \cite{yu2024moeadapters,yu2025moeadapterspp} first apply MoE to continual image classification, but their network is not designed for image quality assessment and cannot precisely identify the dataset of a test image. MAC-IQA uses wavelet-aware vision expert adapters and text expert adapters to extract quality-related features, along with learnable quality-level text prompts. We also apply multi-layer Mahalanobis identification (MMI) and probabilistic mixed routing (PMR) to precisely and accurately compose the experts.

%% file: sec/3_method.tex
\section{Method}
\label{sec:method}

\begin{figure*}[t]
\centering
\includegraphics[width=\textwidth]{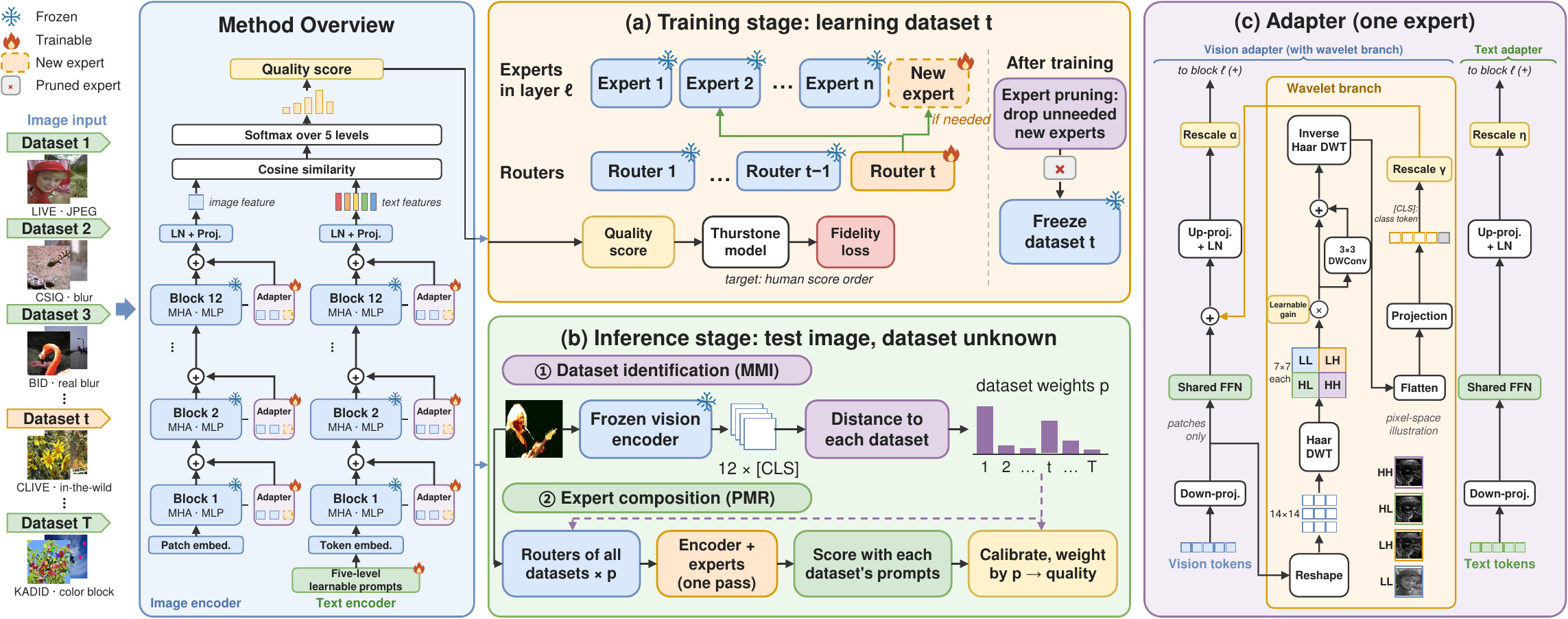}
\caption{Overview of MAC-IQA. Left: datasets arrive one after another and are learned by adapters attached to every block of the frozen CLIP image and text encoders; the score is the expected level over five quality-level prompts. (a) Training on a new dataset: a new expert is added only when needed, the scores are trained with a fidelity loss on in-batch pairs, and unneeded experts are pruned before the dataset is frozen. (b) Inference: MMI estimates dataset weights $p$, and PMR uses $p$ to compose the experts and fuse the scores. (c) One expert, with a wavelet branch on the visual tokens.}
\label{fig:framework}
\end{figure*}

\Cref{fig:framework} gives an overview of MAC-IQA. Built on a frozen CLIP model, it predicts quality by matching an image feature with textual descriptions of quality levels (\cref{sec:scorer}). For each new dataset, it learns expert adapters in both encoders and dataset-specific prompts, and keeps the parameters learned for earlier datasets fixed (\cref{sec:moe}). At test time, it estimates how likely an image is to come from each learned dataset and uses these probabilities to compose the experts and fuse the scores (\cref{sec:composition}). \Cref{sec:training} describes the training strategy.

\subsection{Preliminaries}
\paragraph{Problem Formulation.}
\label{sec:problem}
Continual BIQA learns a sequence of $T$ datasets $\mathcal{D}_1,\dots,\mathcal{D}_T$, where $\mathcal{D}_t=\{(x_n,y_n)\}_{n=1}^{N_t}$ contains images $x_n$ and subjective quality scores $y_n$, a higher score meaning better quality. At stage $t$, only $\mathcal{D}_t$ is available; images of earlier datasets are neither stored nor replayed. After each stage, the model is evaluated on all datasets learned so far without being told which dataset a test image comes from. Because subjective scales differ across datasets, we learn to rank images within each dataset rather than regress their absolute scores (\cref{sec:loss}).

\paragraph{Vision-Language Quality Scoring.}
\label{sec:scorer}
We follow the vision-language scoring of LIQE~\cite{zhang2023liqe} with five quality levels $c=1,\dots,5$: \emph{bad}, \emph{poor}, \emph{fair}, \emph{good}, and \emph{perfect}. Instead of a hand-crafted prompt, each dataset $t$ learns context vectors shared by the five levels; the prompt for level $c$ is this context followed by the level word and the word \emph{quality}. Let $\bm{u}_{t,c}$ be the text feature of this prompt and $\bm{f}_t(x)$ the image feature obtained with the adapters of dataset $t$, both $\ell_2$-normalized. The level probabilities are
\begin{equation}
\pi_{t,c}(x)=\frac{\exp\big(\cos(\bm{f}_t(x),\bm{u}_{t,c})/\tau_0\big)}{\sum_{c'=1}^{5}\exp\big(\cos(\bm{f}_t(x),\bm{u}_{t,c'})/\tau_0\big)},
\label{eq:prob}
\end{equation}
where $\tau_0$ is the temperature learned by CLIP~\cite{radford2021clip}, and the quality score is the expected level, $q_t(x)=\sum_{c=1}^{5}c\,\pi_{t,c}(x)$. The pretrained CLIP parameters remain frozen throughout.

\subsection{Vision-Language Expert Adapters}
\label{sec:moe}
Existing IQA datasets differ in image content, distortion type, and rating scale. A frozen backbone cannot fit all of them, whereas updating shared weights overwrites what was learned before. We attach a pool of lightweight experts to every Transformer block and give each dataset its own routers, so that a new dataset can reuse earlier experts without changing them. Since quality prediction depends on low-level signals and on the match between image and text, we add a wavelet branch to the vision experts and also place experts in the text encoder.

\paragraph{Expert Routing.}
Let $\widetilde{\bm H}_l=\mathrm{Block}_l(\bm H_{l-1})$ be the output of the frozen block $l\in\{1,\dots,L\}$ of the vision encoder, whose input tokens are $\bm H_{l-1}$, and let $E_{l,i}$ be the $i$-th expert attached to this block. For dataset $t$, a router reads the class token ([CLS]) $\bm h_l$ of $\widetilde{\bm H}_l$, computes logits $\bm R_{t,l}^{\top}\bm h_l$ over the experts with its weights $\bm R_{t,l}$, keeps the two largest, and normalizes them with a softmax into gates $g_{t,l,i}$ for the selected experts $i\in\mathcal S_{t,l}$. The block output is
\begin{equation}
\bm H_l=\widetilde{\bm H}_l+s_{t,l}\sum_{i\in\mathcal S_{t,l}}g_{t,l,i}\,E_{l,i}(\widetilde{\bm H}_l),
\label{eq:moe}
\end{equation}
where $s_{t,l}$ is a learned residual scale. Input-dependent Gaussian noise is added to the logits during training. Once dataset $t$ has been learned, its routers and scales are frozen.

\paragraph{Wavelet-Aware Vision Expert Adapters.}
Blur, noise, and compression alter the local frequency content of an image, which token-wise layers alone capture poorly. A vision expert therefore runs a wavelet branch in parallel with its token-wise transformation (\cref{fig:framework}(c)). It projects the block output into a low-dimensional bottleneck, $\bm Z=A_{l,i}(\widetilde{\bm H}_l)$, and computes
\begin{equation}
E_{l,i}(\widetilde{\bm H}_l)=\alpha_{l,i}\,\mathrm{LN}\big(B_{l,i}[\varphi_i(\bm Z)+\gamma_{l,i}\mathcal W_{l,i}(\bm Z)]\big),
\label{eq:expert}
\end{equation}
where $B_{l,i}$ projects back to the token width, $\mathrm{LN}$ is layer normalization, $\alpha_{l,i}$ and $\gamma_{l,i}$ are learned scalars, and $\varphi_i$ is a two-layer feedforward network (FFN) shared by all experts with index $i$, across blocks and across the two encoders. The wavelet branch $\mathcal W_{l,i}$ applies a Haar transform to the grid of patch tokens, reweights and filters each subband, transforms it back, and leaves the class token unchanged.

\paragraph{Text Expert Adapters.}
The score in \cref{eq:prob} compares image and text features. If only the image side were adapted, visual features would have to move toward fixed text features. We therefore also attach experts to every block of the text encoder, so that the quality descriptions can adapt to each dataset. A text expert $E^{\mathrm{txt}}_{l,i}$ has its own projections, layer normalization, and output scale $\eta_{l,i}$, but shares $\varphi_i$ with the vision experts and has no wavelet branch. Prompts carry no image content, so dataset $t$ routes them with its visual gates averaged over its training batches, $\bar g_{t,l,i}$: the output of text block $l$ is $\widetilde{\bm X}_l+s_{t,l}\sum_i\bar g_{t,l,i}E^{\mathrm{txt}}_{l,i}(\widetilde{\bm X}_l)$, where $\widetilde{\bm X}_l$ is the output of the frozen text block. The text features thus depend only on the dataset and can be cached after training.

\subsection{Distribution-Guided Expert Composition}
\label{sec:composition}
\begin{figure}[t]
\centering
\includegraphics[width=\linewidth]{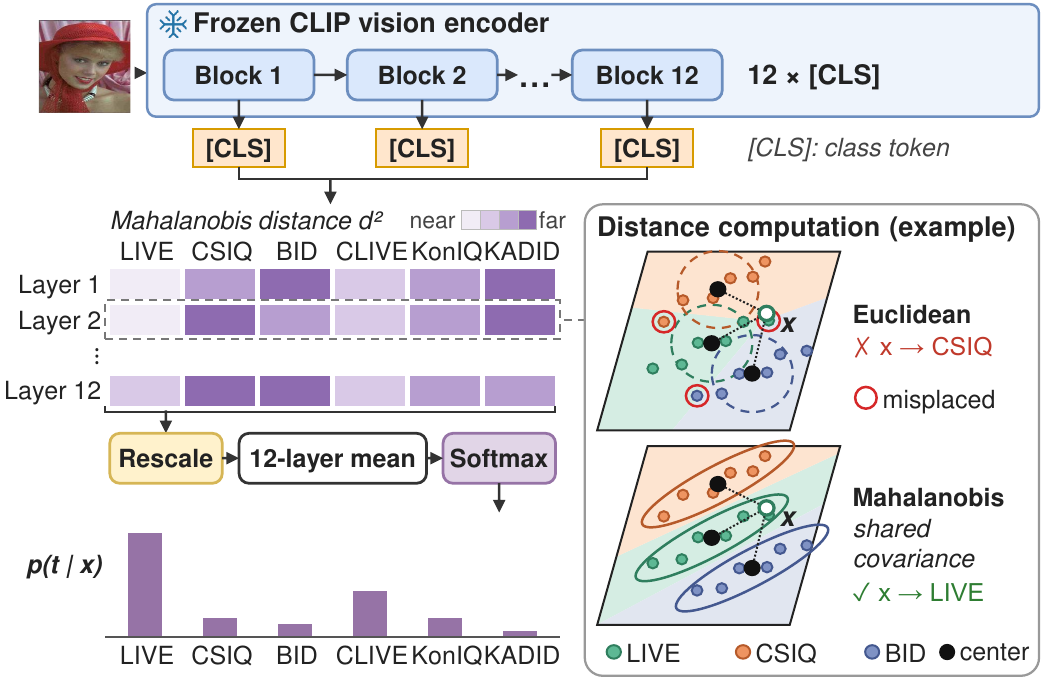}
\caption{Multi-layer Mahalanobis identification (MMI). Distances between the frozen [CLS] feature of every block and each dataset are averaged over layers and mapped to weights $p(t\mid x)$. Right: Euclidean versus Mahalanobis assignment (schematic).}
\label{fig:mlmi_schematic}
\end{figure}
During training, the dataset identity is known and selects the routers. At test time, an image arrives without its dataset label and may resemble several learned datasets. Assigning an image to a single dataset alters the representation at every adapted layer whenever the assignment is wrong. We instead estimate a probability for each learned dataset with multi-layer Mahalanobis identification (MMI) and use these probabilities to combine the experts of all datasets with probabilistic mixed routing (PMR).

\paragraph{Multi-Layer Mahalanobis Identification.}
\label{sec:mlmi}
IQA datasets differ in both content and distortion, which CLIP encodes at different depths, and the features of a dataset spread unevenly across directions, so a Euclidean distance to the dataset center overweights directions of large within-dataset variation. MMI therefore averages Mahalanobis distances over all blocks (\cref{fig:mlmi_schematic}). Let $\bm z_l(x)$ be the [CLS] feature of block $l$ of the vision encoder without adapters, standardized per dimension. For each learned dataset, we cache the frozen [CLS] features of up to 2,000 training images; these features are used only to fit the following statistics, not for training, and the images themselves are not kept. From them we estimate at each block the dataset means $\bm m_{t,l}$ and a covariance $\bm\Sigma_l$ shared by all datasets, shrunk toward a scaled identity: $\hat{\bm\Sigma}_l=(1-\beta)\bm\Sigma_l+\beta\,\mathrm{tr}(\bm\Sigma_l)\bm I/D$, where $\beta\in[0,1]$ is the shrinkage weight and $D$ is the feature width. With $d^2_{t,l}(x)$ the squared Mahalanobis distance between $\bm z_l(x)$ and $\bm m_{t,l}$ under $\hat{\bm\Sigma}_l$, the dataset probabilities are
\begin{equation}
p(t\mid x)\propto\exp\Big(-\frac{\tau}{2L}\sum_{l=1}^{L}\frac{D}{\nu_l}\,d^2_{t,l}(x)\Big),
\label{eq:mlmi}
\end{equation}
normalized over the learned datasets. Here $\nu_l$, the mean squared distance of training images to their own dataset mean, puts the blocks on a common scale, and the inverse temperature $\tau$ controls how sharply $p(t\mid x)$ concentrates on the nearest datasets.
\begin{figure}[t]
\centering
\includegraphics[width=\linewidth]{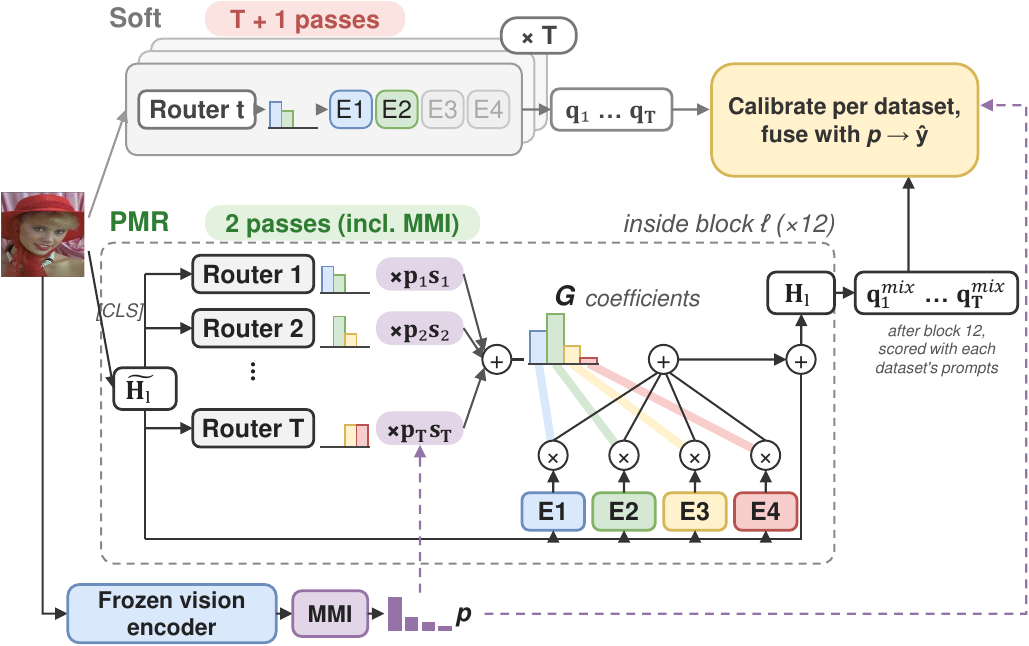}
\caption{PMR versus soft fusion. Soft fusion (gray) encodes the image once per learned dataset; PMR (color) weights the routers of all datasets by $p(t\mid x)$ in every block and runs one adapted pass (schematic).}
\label{fig:pmr}
\end{figure}

\paragraph{Probabilistic Mixed Routing.}
\label{sec:pmr}
Given $p(t\mid x)$, hard routing follows only the most likely dataset, while soft fusion runs the adapted encoder once for each of the $T$ datasets and fuses their scores. PMR instead mixes the routers of all datasets inside every block, so only one adapted pass is needed (\cref{fig:pmr}). It works in three steps. (i)~\emph{Mixing the gates.} After block $l$, the router of every dataset $t$ reads the same [CLS] token and selects two experts with gates $g_{t,l,i}(x)$, where $g_{t,l,i}=0$ for experts not selected by, or added after, dataset $t$. PMR weights these gates by the dataset probabilities and the router scales $s_{t,l}$:
\begin{equation}
G_{l,i}(x)=\sum_{t}p(t\mid x)\,s_{t,l}\,g_{t,l,i}(x).
\label{eq:pmr}
\end{equation}
(ii)~\emph{One adapted pass.} Expert $i$ of block $l$ thus receives the weight $G_{l,i}(x)$, and the block outputs $\widetilde{\bm H}_l+\sum_iG_{l,i}(x)\,E_{l,i}(\widetilde{\bm H}_l)$; each selected expert is evaluated once. (iii)~\emph{Fusing the scores.} The prompts of every dataset $t$ score the resulting image feature, giving $q_t^{\mathrm{mix}}(x)$. Since the datasets use different score scales, a piecewise-linear percentile map $F_t$, fitted on the scores of dataset $t$'s validation images along its own path, maps each score to $[0,1]$, and the prediction is $\hat y(x)=\sum_t p(t\mid x)\,F_t\big(q_t^{\mathrm{mix}}(x)\big)$. Soft fusion uses the same maps and weights. Including identification, PMR encodes each image twice and soft fusion $T+1$ times.

PMR is not numerically equivalent to soft fusion: soft fusion averages the scores of $T$ separate passes, each through the experts of one dataset, whereas PMR mixes the experts of all datasets inside every block with the MMI weights. Its single pass therefore yields one feature that already blends the paths of the datasets most similar to the test image, which is why it keeps the accuracy of soft fusion at a lower cost (\cref{tab:matched_main}).

\subsection{Training Strategy}
\label{sec:training}
\paragraph{Training Objective.}
\label{sec:loss}
Following the released implementation of LIQE~\cite{zhang2023liqe}, we compare all image pairs within a batch, so scores are never compared across datasets. For images $x_a$ and $x_b$ with scores $y_a$ and $y_b$, the target is $r_{ab}=\mathbf{1}[y_a>y_b]+\frac12\mathbf{1}[y_a=y_b]$, and the Thurstone model~\cite{thurstone1927law} with unit variance of the score difference predicts $\hat r_{ab}=\Phi\big(q_t(x_a)-q_t(x_b)\big)$, where $\Phi$ is the standard normal cumulative distribution function. We minimize the fidelity loss~\cite{tsai2007frank} averaged over all pairs:
\begin{equation}
\ell_{ab}=1-\sqrt{\hat r_{ab}\,r_{ab}}-\sqrt{(1-\hat r_{ab})(1-r_{ab})}.
\label{eq:fidelity}
\end{equation}

\paragraph{Training Procedure.}
Each block starts with two experts, trained on the first dataset. For each later dataset, one expert is added to every block if, for a few training images of the new dataset, the mean reconstruction-error $z$-score exceeds a threshold under the autoencoders of all learned datasets, each fitted on that dataset's frozen seventh-block [CLS] features and used only for this test. Dataset $t$ then trains its routers, scales, prompts, and any new experts, while all earlier parameters stay frozen; earlier experts can be reused but not modified.

\paragraph{Expert Pruning.}
\label{sec:pruning}
Expansion adds an expert to every block, but not every block needs one. After training dataset $t$, we try to remove its new experts one at a time, starting from the one whose removal alone costs the least SRCC on the current training images, and keep a removal only if the total SRCC drop stays within a tolerance $\epsilon$ and the block keeps at least two experts. Since the routers of earlier datasets cover only the experts that existed when they were created, pruning leaves their paths unchanged.

%% file: sec/4_experiments.tex
\section{Experiments}
\label{sec:exp}
We first compare MAC-IQA with existing continual methods on the standard six-dataset sequence (\cref{sec:main}) and then ablate each of its components (\cref{sec:ablation}).
\input{tabs/main}
\input{tabs/indices}

\subsection{Experimental Setup}
\label{sec:setup}
\paragraph{Datasets and Protocol.}
We follow the standard continual BIQA sequence LIVE~\cite{sheikh2006live} $\rightarrow$ CSIQ~\cite{larson2010csiq} $\rightarrow$ BID~\cite{ciancio2011bid} $\rightarrow$ CLIVE~\cite{ghadiyaram2016clive} $\rightarrow$ KonIQ-10k~\cite{hosu2020koniq} $\rightarrow$ KADID-10k~\cite{lin2019kadid}, as in~\cite{zhang2023biqacl,zhang2024tsn}. LIVE, CSIQ, and KADID-10k contain synthetic distortions, whereas BID, CLIVE, and KonIQ-10k contain authentic distortions. Each dataset is split into 70\% training, 10\% validation, and 20\% test images; for the synthetic datasets, all images derived from the same reference image fall into the same split.

\paragraph{Evaluation Metrics.}
We report the Spearman rank-order correlation coefficient (SRCC) and the Pearson linear correlation coefficient (PLCC, without nonlinear fitting) on each test set after the last stage, together with their means over the six datasets (mSRCC and mPLCC). To separate learning new datasets from retaining old ones, we also report the plasticity index (mPI), the stability index (mSI), and their average (mPSI) as defined by Zhang \etal~\cite{zhang2023biqacl}. Higher is better for all metrics.

\paragraph{Compared Methods.}
All compared methods use the same frozen CLIP ViT-B/16 backbone and vision-language quality scoring as ours, so that they differ only in how they learn continually. They fall into four groups: (i) sequential fine-tuning with a single head (SH-CL) and with dataset-specific heads (MH-CL-KG); (ii) regularization-based methods, EWC-KG~\cite{kirkpatrick2017ewc}, SI-KG~\cite{zenke2017si}, MAS-KG~\cite{aljundi2018mas}, and SH-CL + LwF~\cite{li2018lwf}; (iii) prompt-based methods, L2P~\cite{wang2022l2p} and DualPrompt~\cite{wang2022dualprompt}; and (iv) continual BIQA methods, LwF-KG~\cite{zhang2023biqacl}, TSN-IQA~\cite{zhang2024tsn}, and CMKernel-KG~\cite{li2024cmkernel}. The suffix KG denotes K-means gating over dataset-specific heads~\cite{zhang2023biqacl}. Joint training on all six datasets, with each dataset seen for the same 15 epochs, and separate learning (SL) serve as references; SL re-initializes the trainable parameters before each dataset. We also list the results reported in the original papers, which use CNN backbones.

\paragraph{Implementation Details.}
Both CLIP encoders are frozen; the vision feature width is $D=768$, each encoder has $L=12$ blocks, and the CLIP temperature is $\tau_0=0.01$. Each expert has a 64-dimensional bottleneck, routers select two experts, and each dataset learns four prompt vectors. Each dataset is trained for 15 epochs with AdamW. All results average three training seeds.

\subsection{Comparison with Existing Methods}
\label{sec:main}

\paragraph{Evaluation of Final Accuracy.}
MAC-IQA achieves the best mean SRCC and PLCC among the continual methods; it matches joint training in mean SRCC (0.895) and exceeds it in mean PLCC (0.892 vs.\ 0.881; \cref{tab:main}). Joint training shares a single adapter across all datasets and is therefore not an upper bound for dataset-specific paths: routing each test image through the path of its true dataset is slightly less accurate than PMR, which does not know the identity. Among the baselines, sequential fine-tuning fits the last dataset, KADID-10k, best but forgets the authentic datasets learned before it, whereas the regularization-based and continual BIQA methods keep the early datasets but fit KADID-10k poorly.

\input{tabs/stage}
\input{tabs/new6}
\paragraph{Evaluation of Plasticity and Stability.}
MAC-IQA is nearly as plastic as SH-CL and the most stable of all methods (\cref{tab:continual_indices}), whereas the baselines trade learning against retaining: SH-CL and MH-CL-KG have the highest plasticity but low stability, and the regularization-based methods the opposite. This is because each new dataset is learned by its own routers and experts while earlier paths stay fixed. Accordingly, the SRCC of MAC-IQA on LIVE and CSIQ stays nearly unchanged as later datasets arrive, and that on BID and CLIVE even increases after KonIQ-10k is learned, since experts added for later datasets can be reused through composition; in contrast, TSN-IQA loses much of its CSIQ performance once KonIQ-10k is learned (from 0.880 to 0.781; \cref{tab:stage_core}). On the six default datasets, the advantage also holds for eight learning orders (one seed per order; \cref{tab:order}): MAC-IQA leads all compared baselines on every continual metric (mSRCC $0.898\pm0.004$ across orders, versus at most 0.864), and as the sequence grows its mPSI drops only from 0.947 to 0.944, whereas those of the baselines drop by 0.010--0.016.
\begin{table}[t]
\centering
\input{tabs/order}

\end{table}

\paragraph{Evaluation on a Second Dataset Sequence.}
The advantage of MAC-IQA also holds on datasets with other content. A second sequence, KonIQ-10k $\rightarrow$ KADID-10k $\rightarrow$ SPAQ $\rightarrow$ GFIQA-20k $\rightarrow$ AGIQA-3K $\rightarrow$ AGHI-QA~\cite{hosu2020koniq,lin2019kadid,fang2020spaq,su2023gfiqa,li2023agiqa3k,li2025aghiqa}, adds smartphone photographs, face images, and AI-generated images. On this sequence (\cref{tab:new6_main}), MAC-IQA again achieves the best mean SRCC and PLCC among the continual methods: its mSRCC is 0.025 above the strongest baseline, TSN-IQA, and 0.014 below joint training (its mPLCC is also lower, 0.866 vs.\ 0.870), with the largest margin on KADID-10k. Methods that forget earlier datasets score higher on the last dataset, AGHI-QA, and on the first, KonIQ-10k, SH-CL + LwF has a higher SRCC and several baselines have a higher PLCC.

\paragraph{Evaluation of Inference Cost.}
MAC-IQA encodes a test image twice (frozen for MMI, adapted for PMR) however many datasets have been learned, whereas soft fusion needs one adapted pass per learned dataset plus one for identification. On an RTX 4090 at batch size 16, it takes 12.6\,ms per image, 2.5$\times$ faster than soft fusion (31.0\,ms), with similar peak memory. Hard routing takes 6.0\,ms but is less accurate (0.888 vs.\ 0.895 mSRCC).

\subsection{Ablation Study}
\label{sec:ablation}
\label{sec:ident}
\label{sec:composition_analysis}
On the default sequence, we remove or replace each component of MAC-IQA while keeping the rest fixed. The variants are numbered in \cref{tab:ablation}; experiment (1) is our model.

\input{tabs/ablation}

\paragraph{Effectiveness of Expert Pruning.}
As shown by experiments (1) and (3) in \cref{tab:ablation}, expert pruning removes about 31\% of the routable experts without lowering mSRCC. The removed experts barely change the SRCC of the dataset that added them, and earlier paths cannot select them.

\paragraph{Effectiveness of Adapters.}
Experts help in both encoders. On a variant without the wavelet branch, adding vision-language experts to a model that learns only dataset-specific prompts raises mSRCC from 0.822 to 0.891, and removing the text-side experts from the pruned variant lowers it from 0.889 to 0.884. In the final model, removing the wavelet branch lowers mSRCC by 0.006 while mSI is unchanged (experiments (1) and (2)), so the frequency cues mainly help the model learn each new dataset rather than retain old ones.

\paragraph{Effectiveness of MMI.}
Replacing the Mahalanobis distance in MMI with the squared Euclidean distance lowers identification accuracy by 15.7 points and mSRCC by 0.018 (experiments (1) and (4)), because the Euclidean distance ignores the shape of each dataset's feature distribution.

\paragraph{Effectiveness of PMR.}
Keeping the identification fixed and replacing its probabilities with uniform weights in the visual composition lowers mSRCC by 0.020 (experiments (1) and (5)), so the composition relies on input-specific weights. PMR matches soft fusion (experiments (1) and (6)) while running one adapted pass instead of six.

%% file: tabs/main.tex
\begin{table*}[t]
\centering
\caption{Final-stage SRCC and PLCC on six datasets (means over three seeds, except \dag). Bold / underline: best / second-best CLIP-based continual result. \dag: results reported in the original papers~\cite{zhang2024tsn,li2024cmkernel} using CNN-based backbone; --: not reported in those papers.}
\label{tab:main}
\setlength{\tabcolsep}{2.4pt}
\footnotesize
\begin{tabular}{l *{14}{c}}
\toprule
\multirow{2}{*}{Method} & \multicolumn{2}{c}{LIVE} & \multicolumn{2}{c}{CSIQ} & \multicolumn{2}{c}{BID} & \multicolumn{2}{c}{CLIVE} & \multicolumn{2}{c}{KonIQ} & \multicolumn{2}{c}{KADID} & \multicolumn{2}{c}{Mean} \\
\cmidrule(lr){2-3} \cmidrule(lr){4-5} \cmidrule(lr){6-7} \cmidrule(lr){8-9} \cmidrule(lr){10-11} \cmidrule(lr){12-13} \cmidrule(lr){14-15}
 & SRCC$\uparrow$ & PLCC$\uparrow$ & SRCC$\uparrow$ & PLCC$\uparrow$ & SRCC$\uparrow$ & PLCC$\uparrow$ & SRCC$\uparrow$ & PLCC$\uparrow$ & SRCC$\uparrow$ & PLCC$\uparrow$ & SRCC$\uparrow$ & PLCC$\uparrow$ & SRCC$\uparrow$ & PLCC$\uparrow$ \\
\midrule
Joint training & 0.950 & 0.920 & 0.843 & 0.823 & 0.889 & 0.891 & 0.887 & 0.881 & 0.906 & 0.880 & 0.895 & 0.893 & 0.895 & 0.881 \\
SL & 0.891 & 0.841 & 0.784 & 0.774 & 0.706 & 0.746 & 0.605 & 0.641 & 0.545 & 0.549 & 0.900 & 0.891 & 0.738 & 0.740 \\
\midrule
LwF-KG$^{\dag}$~\cite{zhang2023biqacl} & 0.900 & -- & 0.789 & -- & 0.813 & -- & 0.774 & -- & 0.852 & -- & 0.762 & -- & 0.815 & -- \\
TSN-IQA$^{\dag}$~\cite{zhang2024tsn} & 0.954 & -- & 0.801 & -- & 0.829 & -- & 0.786 & -- & 0.870 & -- & 0.830 & -- & 0.846 & -- \\
CMKernel-KG$^{\dag}$~\cite{li2024cmkernel} & 0.933 & -- & 0.890 & -- & 0.839 & -- & 0.744 & -- & 0.813 & -- & 0.726 & -- & 0.824 & -- \\
\noalign{\vskip 1pt}\cdashline{1-15}[2pt/2pt]\noalign{\vskip 2pt}
SH-CL & 0.889 & 0.840 & 0.754 & 0.744 & 0.776 & 0.770 & 0.737 & 0.762 & 0.706 & 0.701 & \underline{0.911} & \underline{0.900} & 0.795 & 0.786 \\
MH-CL-KG & 0.893 & 0.838 & 0.777 & 0.783 & 0.817 & 0.814 & 0.748 & 0.785 & 0.738 & 0.737 & \textbf{0.915} & \textbf{0.909} & 0.815 & 0.811 \\
EWC-KG~\cite{kirkpatrick2017ewc} & \textbf{0.945} & 0.909 & \underline{0.832} & 0.812 & \underline{0.868} & \underline{0.887} & 0.829 & 0.849 & 0.845 & 0.858 & 0.791 & 0.761 & 0.852 & 0.846 \\
SI-KG~\cite{zenke2017si} & 0.932 & 0.878 & 0.812 & 0.731 & 0.858 & 0.862 & 0.822 & 0.823 & 0.834 & 0.831 & 0.823 & 0.818 & 0.847 & 0.824 \\
MAS-KG~\cite{aljundi2018mas} & 0.938 & 0.911 & 0.800 & 0.795 & 0.850 & 0.874 & 0.803 & 0.834 & 0.838 & 0.853 & 0.794 & 0.763 & 0.837 & 0.838 \\
SH-CL + LwF~\cite{li2018lwf} & 0.937 & \underline{0.921} & 0.800 & 0.839 & 0.818 & 0.850 & 0.730 & 0.783 & 0.795 & 0.827 & 0.752 & 0.735 & 0.805 & 0.826 \\
L2P~\cite{wang2022l2p} & 0.856 & 0.784 & 0.674 & 0.588 & 0.764 & 0.720 & 0.621 & 0.627 & 0.631 & 0.603 & 0.839 & 0.831 & 0.731 & 0.692 \\
DualPrompt~\cite{wang2022dualprompt} & 0.795 & 0.713 & 0.721 & 0.670 & 0.627 & 0.559 & 0.602 & 0.534 & 0.600 & 0.571 & 0.828 & 0.816 & 0.696 & 0.644 \\
LwF-KG~\cite{zhang2023biqacl} & 0.935 & 0.916 & 0.814 & 0.838 & 0.851 & 0.881 & 0.832 & 0.852 & 0.868 & 0.880 & 0.822 & 0.783 & 0.854 & 0.858 \\
TSN-IQA~\cite{zhang2024tsn} & 0.922 & 0.906 & 0.802 & \underline{0.841} & 0.844 & 0.872 & 0.854 & 0.852 & \underline{0.887} & \underline{0.888} & 0.828 & 0.815 & 0.856 & 0.862 \\
CMKernel-KG~\cite{li2024cmkernel} & 0.936 & 0.915 & 0.806 & 0.822 & 0.864 & \textbf{0.890} & \underline{0.854} & \textbf{0.870} & 0.878 & 0.887 & 0.819 & 0.791 & \underline{0.860} & \underline{0.863} \\
\midrule
\ours & \underline{0.940} & \textbf{0.939} & \textbf{0.867} & \textbf{0.875} & \textbf{0.876} & 0.887 & \textbf{0.879} & \underline{0.858} & \textbf{0.911} & \textbf{0.898} & 0.894 & 0.894 & \textbf{0.895} & \textbf{0.892} \\
\bottomrule
\end{tabular}
\end{table*}

%% file: tabs/indices.tex
\begin{table}[t]
\centering
\caption{Final accuracy (mSRCC, as in \cref{tab:main}), plasticity (mPI), stability (mSI), and their average (mPSI). Bold, underline, and \dag\ as in \cref{tab:main}.}
\label{tab:continual_indices}
\setlength{\tabcolsep}{2.5pt}
\small
\begin{tabular}{l cccc}
\toprule
Method & mSRCC & mPI & mSI & mPSI \\
\midrule
LwF-KG$^{\dag}$~\cite{zhang2023biqacl} & 0.815 & 0.856 & 0.980 & 0.918 \\
TSN-IQA$^{\dag}$~\cite{zhang2024tsn} & 0.846 & 0.853 & 0.979 & 0.916 \\
\noalign{\vskip 1pt}\cdashline{1-5}[2pt/2pt]\noalign{\vskip 2pt}
SH-CL & 0.795 & \textbf{0.893} & 0.930 & 0.912 \\
MH-CL-KG & 0.815 & \underline{0.891} & 0.933 & 0.912 \\
EWC-KG~\cite{kirkpatrick2017ewc} & 0.852 & 0.848 & 0.983 & 0.915 \\
SI-KG~\cite{zenke2017si} & 0.847 & 0.864 & 0.974 & 0.919 \\
MAS-KG~\cite{aljundi2018mas} & 0.837 & 0.832 & 0.984 & 0.908 \\
SH-CL + LwF~\cite{li2018lwf} & 0.805 & 0.787 & \underline{0.994} & 0.891 \\
L2P~\cite{wang2022l2p} & 0.731 & 0.848 & 0.913 & 0.881 \\
DualPrompt~\cite{wang2022dualprompt} & 0.696 & 0.824 & 0.876 & 0.850 \\
LwF-KG~\cite{zhang2023biqacl} & 0.854 & 0.848 & 0.982 & 0.915 \\
TSN-IQA~\cite{zhang2024tsn} & 0.856 & 0.860 & 0.979 & \underline{0.920} \\
CMKernel-KG~\cite{li2024cmkernel} & \underline{0.860} & 0.854 & 0.981 & 0.918 \\
\midrule
\ours & \textbf{0.895} & 0.889 & \textbf{0.995} & \textbf{0.942} \\
\bottomrule
\end{tabular}
\end{table}

%% file: tabs/stage.tex
\begin{table}[t]
\centering
\caption{Stage-wise SRCC of MAC-IQA and the three strongest baselines (three seeds). Rows: after learning each dataset; gray: not yet learned; bold: best per stage.}
\label{tab:stage_core}
\footnotesize
\setlength{\tabcolsep}{2pt}
\begin{tabular}{l cccccc}
\toprule
After & LIVE & CSIQ & BID & CLIVE & KonIQ & KADID \\
\midrule
\multicolumn{7}{l}{\textit{CMKernel-KG}} \\
LIVE & 0.933 & \textcolor{gray}{0.752} & \textcolor{gray}{0.725} & \textcolor{gray}{0.583} & \textcolor{gray}{0.639} & \textcolor{gray}{0.681} \\
CSIQ & \textbf{0.946} & 0.822 & \textcolor{gray}{0.725} & \textcolor{gray}{0.605} & \textcolor{gray}{0.679} & \textcolor{gray}{0.669} \\
BID & \textbf{0.942} & 0.822 & 0.839 & \textcolor{gray}{0.762} & \textcolor{gray}{0.754} & \textcolor{gray}{0.700} \\
CLIVE & 0.940 & 0.833 & 0.854 & 0.827 & \textcolor{gray}{0.779} & \textcolor{gray}{0.719} \\
KonIQ & 0.936 & 0.813 & 0.872 & 0.861 & 0.888 & \textcolor{gray}{0.727} \\
KADID & 0.936 & 0.806 & 0.864 & 0.854 & 0.878 & 0.819 \\
\midrule
\multicolumn{7}{l}{\textit{TSN-IQA}} \\
LIVE & 0.893 & \textcolor{gray}{0.775} & \textcolor{gray}{0.655} & \textcolor{gray}{0.624} & \textcolor{gray}{0.570} & \textcolor{gray}{0.690} \\
CSIQ & 0.897 & \textbf{0.891} & \textcolor{gray}{0.641} & \textcolor{gray}{0.637} & \textcolor{gray}{0.582} & \textcolor{gray}{0.722} \\
BID & 0.891 & \textbf{0.896} & 0.810 & \textcolor{gray}{0.766} & \textcolor{gray}{0.687} & \textcolor{gray}{0.719} \\
CLIVE & 0.896 & \textbf{0.880} & 0.825 & 0.846 & \textcolor{gray}{0.724} & \textcolor{gray}{0.723} \\
KonIQ & 0.916 & 0.781 & 0.846 & 0.855 & 0.895 & \textcolor{gray}{0.722} \\
KADID & 0.922 & 0.802 & 0.844 & 0.854 & 0.887 & 0.828 \\
\midrule
\multicolumn{7}{l}{\textit{LwF-KG}} \\
LIVE & 0.933 & \textcolor{gray}{0.751} & \textcolor{gray}{0.722} & \textcolor{gray}{0.582} & \textcolor{gray}{0.639} & \textcolor{gray}{0.680} \\
CSIQ & 0.942 & 0.827 & \textcolor{gray}{0.719} & \textcolor{gray}{0.590} & \textcolor{gray}{0.661} & \textcolor{gray}{0.673} \\
BID & 0.933 & 0.821 & 0.820 & \textcolor{gray}{0.731} & \textcolor{gray}{0.732} & \textcolor{gray}{0.698} \\
CLIVE & 0.933 & 0.816 & 0.839 & 0.806 & \textcolor{gray}{0.767} & \textcolor{gray}{0.714} \\
KonIQ & 0.931 & 0.803 & 0.857 & 0.837 & 0.880 & \textcolor{gray}{0.730} \\
KADID & 0.935 & 0.814 & 0.851 & 0.832 & 0.868 & 0.822 \\
\midrule
\multicolumn{7}{l}{\textit{\ours}} \\
LIVE & \textbf{0.939} & \textcolor{gray}{0.768} & \textcolor{gray}{0.752} & \textcolor{gray}{0.597} & \textcolor{gray}{0.651} & \textcolor{gray}{0.663} \\
CSIQ & 0.940 & 0.861 & \textcolor{gray}{0.747} & \textcolor{gray}{0.608} & \textcolor{gray}{0.669} & \textcolor{gray}{0.636} \\
BID & \textbf{0.942} & 0.861 & \textbf{0.852} & \textcolor{gray}{0.782} & \textcolor{gray}{0.755} & \textcolor{gray}{0.651} \\
CLIVE & \textbf{0.943} & 0.863 & \textbf{0.861} & \textbf{0.870} & \textcolor{gray}{0.787} & \textcolor{gray}{0.675} \\
KonIQ & \textbf{0.941} & \textbf{0.857} & \textbf{0.881} & \textbf{0.881} & \textbf{0.918} & \textcolor{gray}{0.703} \\
KADID & \textbf{0.940} & \textbf{0.867} & \textbf{0.876} & \textbf{0.879} & \textbf{0.911} & \textbf{0.894} \\
\bottomrule
\end{tabular}
\end{table}

%% file: tabs/new6.tex
\begin{table*}[t]
\centering
\caption{Final-stage SRCC and PLCC on the second sequence, learned left to right (three seeds). Bold / underline: best / second-best continual result.}
\label{tab:new6_main}
\setlength{\tabcolsep}{2.4pt}
\footnotesize
\begin{tabular}{l *{14}{c}}
\toprule
\multirow{2}{*}{Method} & \multicolumn{2}{c}{KonIQ} & \multicolumn{2}{c}{KADID} & \multicolumn{2}{c}{SPAQ} & \multicolumn{2}{c}{GFIQA} & \multicolumn{2}{c}{AGIQA-3K} & \multicolumn{2}{c}{AGHI-QA} & \multicolumn{2}{c}{Mean} \\
\cmidrule(lr){2-3} \cmidrule(lr){4-5} \cmidrule(lr){6-7} \cmidrule(lr){8-9} \cmidrule(lr){10-11} \cmidrule(lr){12-13} \cmidrule(lr){14-15}
 & SRCC$\uparrow$ & PLCC$\uparrow$ & SRCC$\uparrow$ & PLCC$\uparrow$ & SRCC$\uparrow$ & PLCC$\uparrow$ & SRCC$\uparrow$ & PLCC$\uparrow$ & SRCC$\uparrow$ & PLCC$\uparrow$ & SRCC$\uparrow$ & PLCC$\uparrow$ & SRCC$\uparrow$ & PLCC$\uparrow$ \\
\midrule
Joint training & 0.914 & 0.879 & 0.905 & 0.902 & 0.919 & 0.908 & 0.963 & 0.937 & 0.865 & 0.856 & 0.751 & 0.740 & 0.886 & 0.870 \\
SL & 0.304 & 0.293 & 0.454 & 0.393 & 0.580 & 0.475 & 0.578 & 0.551 & 0.640 & 0.596 & 0.789 & 0.772 & 0.558 & 0.513 \\
\midrule
SH-CL & 0.570 & 0.443 & 0.616 & 0.490 & 0.790 & 0.612 & 0.811 & 0.735 & 0.818 & 0.691 & \textbf{0.772} & \textbf{0.760} & 0.730 & 0.622 \\
MH-CL-KG & 0.587 & 0.497 & 0.624 & 0.560 & 0.770 & 0.637 & 0.856 & 0.811 & 0.815 & 0.693 & \underline{0.770} & \underline{0.755} & 0.737 & 0.659 \\
EWC-KG~\cite{kirkpatrick2017ewc} & 0.895 & 0.893 & 0.798 & 0.801 & 0.893 & 0.883 & 0.931 & 0.908 & 0.805 & 0.821 & 0.585 & 0.553 & 0.818 & 0.810 \\
SI-KG~\cite{zenke2017si} & 0.783 & 0.713 & 0.741 & 0.700 & 0.864 & 0.788 & 0.924 & 0.859 & 0.814 & 0.763 & 0.709 & 0.708 & 0.806 & 0.755 \\
MAS-KG~\cite{aljundi2018mas} & 0.902 & \underline{0.904} & 0.782 & 0.783 & 0.891 & 0.887 & 0.929 & 0.910 & 0.801 & 0.823 & 0.579 & 0.541 & 0.814 & 0.808 \\
SH-CL + LwF~\cite{li2018lwf} & \textbf{0.924} & \textbf{0.915} & 0.740 & 0.732 & 0.900 & 0.876 & 0.930 & 0.905 & 0.767 & 0.798 & 0.427 & 0.308 & 0.781 & 0.756 \\
L2P~\cite{wang2022l2p} & 0.391 & 0.350 & 0.553 & 0.476 & 0.674 & 0.540 & 0.736 & 0.678 & 0.704 & 0.634 & 0.757 & 0.746 & 0.636 & 0.571 \\
DualPrompt~\cite{wang2022dualprompt} & 0.283 & 0.269 & 0.582 & 0.479 & 0.699 & 0.603 & 0.606 & 0.524 & 0.656 & 0.637 & 0.717 & 0.712 & 0.591 & 0.538 \\
LwF-KG~\cite{zhang2023biqacl} & 0.890 & 0.902 & 0.798 & 0.795 & 0.897 & 0.895 & 0.939 & 0.925 & 0.829 & 0.851 & 0.676 & 0.637 & 0.838 & 0.834 \\
TSN-IQA~\cite{zhang2024tsn} & 0.885 & 0.883 & \underline{0.802} & \underline{0.802} & \underline{0.904} & \underline{0.898} & \underline{0.943} & 0.925 & \underline{0.856} & \textbf{0.872} & 0.690 & 0.680 & \underline{0.847} & \underline{0.843} \\
CMKernel-KG~\cite{li2024cmkernel} & 0.886 & 0.899 & 0.800 & 0.796 & 0.898 & 0.896 & 0.941 & \underline{0.929} & 0.819 & 0.847 & 0.672 & 0.640 & 0.836 & 0.835 \\
\midrule
\ours & \underline{0.905} & 0.893 & \textbf{0.891} & \textbf{0.892} & \textbf{0.906} & \textbf{0.910} & \textbf{0.962} & \textbf{0.951} & \textbf{0.872} & \underline{0.853} & 0.699 & 0.694 & \textbf{0.872} & \textbf{0.866} \\
\bottomrule
\end{tabular}
\end{table*}

%% file: tabs/order.tex
\centering
\caption{Eight learning orders (one training seed per order). Top: mean $\pm$ sample SD across orders. Bottom: mPSI after the first $k$ datasets, averaged over orders.}
\label{tab:order}
\setlength{\tabcolsep}{3pt}
\small
\resizebox{\linewidth}{!}{%
\begin{tabular}{lccccc}
\toprule
Metric & LwF-KG & TSN-IQA & \makecell{CMKernel\\-KG} & EWC-KG & \ours \\
\midrule
mSRCC & $0.857{\pm}0.004$ & $0.855{\pm}0.005$ & $0.864{\pm}0.005$ & $0.851{\pm}0.009$ & $\mathbf{0.898}{\pm}0.004$ \\
mPI & $0.863{\pm}0.011$ & $0.860{\pm}0.010$ & $0.867{\pm}0.013$ & $0.855{\pm}0.014$ & $\mathbf{0.897}{\pm}0.008$ \\
mSI & $0.978{\pm}0.010$ & $0.980{\pm}0.010$ & $0.976{\pm}0.011$ & $0.979{\pm}0.009$ & $\mathbf{0.990}{\pm}0.009$ \\
mPSI & $0.921{\pm}0.005$ & $0.920{\pm}0.005$ & $0.922{\pm}0.006$ & $0.917{\pm}0.008$ & $\mathbf{0.944}{\pm}0.005$ \\
\midrule
\multicolumn{6}{l}{\textit{mPSI after $k$ datasets}} \\
$k=2$ & 0.934 & 0.933 & 0.932 & 0.933 & \textbf{0.947} \\
$k=3$ & 0.931 & 0.928 & 0.930 & 0.928 & \textbf{0.945} \\
$k=4$ & 0.925 & 0.923 & 0.925 & 0.923 & \textbf{0.944} \\
$k=5$ & 0.920 & 0.918 & 0.921 & 0.917 & \textbf{0.942} \\
$k=6$ & 0.921 & 0.920 & 0.922 & 0.917 & \textbf{0.944} \\
\bottomrule
\end{tabular}}

%% file: tabs/ablation.tex
\begin{table}[t]
\centering
\caption{Ablations on the default sequence (three seeds). (4)--(6) change only the inference of model (1). \#Exp.: routable experts; ID Acc.: identification accuracy (\%).}
\label{tab:ablation}
\label{tab:router}
\label{tab:matched_main}
\setlength{\tabcolsep}{1.5pt}
\footnotesize
\begin{tabular}{cl cccccc}
\toprule
No. & Setting & \#Exp. & \makecell{ID\\Acc.} & mSRCC & mPI & mSI & mPSI \\
\midrule
(1) & MAC-IQA (MMI + PMR) & 58 & 95.7 & 0.895 & 0.889 & 0.995 & 0.942 \\
\midrule
\multicolumn{8}{l}{\textit{Expert design}} \\
(2) & w/o wavelet branch & 61 & 95.7 & 0.889 & 0.883 & 0.995 & 0.939 \\
(3) & w/o expert pruning & 84 & 95.7 & 0.895 & 0.887 & 0.994 & 0.940 \\
\multicolumn{8}{l}{\textit{Identification (MMI)}} \\
(4) & Squared Euclidean & 58 & 80.0 & 0.877 & 0.883 & 0.985 & 0.934 \\
\multicolumn{8}{l}{\textit{Composition (PMR)}} \\
(5) & Uniform weights & 58 & 95.7 & 0.875 & 0.871 & 0.988 & 0.929 \\
(6) & Soft fusion & 58 & 95.7 & 0.892 & 0.888 & 0.996 & 0.942 \\
\bottomrule
\end{tabular}
\end{table}

%% file: sec/5_conclusion.tex
\section{Conclusion}
\label{sec:conclusion}

In this paper, we propose MAC-IQA, a vision-language framework with distribution-guided mixture-of-experts adapters for continual blind IQA. Built upon pretrained CLIP, MAC-IQA incorporates lightweight wavelet-aware vision expert adapters and text expert adapters into both encoders to learn dataset-specific quality representations. During training, the expert pool is progressively expanded to cover new datasets while retaining previously learned knowledge. For inference, we introduce multi-layer Mahalanobis identification (MMI) to estimate dataset identity probabilities based on dataset-specific feature distributions. Based on these probabilities, probabilistic mixed routing (PMR) efficiently composes experts to predict image quality without repeatedly encoding test images. Finally, an expert pruning strategy is employed to balance prediction performance and model capacity. Extensive experiments demonstrate that MAC-IQA consistently outperforms existing continual blind IQA methods.

\paragraph{Limitations and Future Work.}
MAC-IQA progressively adds new experts when a new dataset comes, which will contains more and more experts. Even our expert is a lightweight adapter, how to effectively constrain the number of experts is a promising direction. Besides, adopting MAC-IQA to other domains such as video quality assessment will be an open problem.